%% file: main.tex
\documentclass[10pt,twocolumn,letterpaper]{article}
\usepackage[pagenumbers]{cvpr}

\usepackage{colortbl,multirow,pifont,algorithm,algorithmic}
\definecolor{lightblue}{HTML}{F0F8FF}
\newcommand{\cmark}{\ding{51}}
\newcommand{\xmark}{\ding{55}}

\definecolor{cvprblue}{rgb}{0.21,0.49,0.74}
\usepackage[pagebackref,breaklinks,colorlinks,allcolors=cvprblue]{hyperref}
\hypersetup{pdftitle={ViFlow-KV: Visual-Flow Guided KV Eviction For Multimodal Reasoning},
  pdfauthor={Hengbo Xu, Shengjie Jin, Yujie Guo, Tiancheng Xing, Zhiwu Lu}}
\def\confName{CVPR}
\def\confYear{2027}

\title{ViFlow-KV: Visual-Flow Guided KV Eviction For Multimodal Reasoning}

\author{Hengbo Xu \quad Shengjie Jin \quad Yujie Guo \quad Tiancheng Xing \quad Zhiwu Lu\thanks{Corresponding author.}\\ Gaoling School of Artificial Intelligence, Renmin University of China, Beijing, China\\ {\tt\small hengboxu@ruc.edu.cn, luzhiwu@ruc.edu.cn}}

\begin{document}
\maketitle
\AddToHook{env/abstract/begin}{\linespread{0.97}\selectfont}
\input{sec/0_abstract}    
\vspace{-10pt}
\input{sec/1_intro}

\input{sec/2_motivation}
\input{sec/3_method}

\input{sec/4_experiments}

\input{sec/5_related}

\input{sec/6_conclusion}

\input{sec/7_statements}
{
    \small
    \bibliographystyle{ieeenat_fullname}
    \bibliography{main}
}

\input{sec/X_suppl}

\end{document}

%% file: sec/0_abstract.tex
\begin{abstract}

Long-horizon multimodal reasoning combines dense visual inputs with growing textual trajectories, making KV cache memory a major inference bottleneck.
However, existing KV cache eviction methods treat visual input and textual reasoning states separately, overlooking their evolving interactions.
Our analysis reveals an evolving \textbf{visual flow}: as reasoning progresses, attention to original visual states declines, while visual evidence is progressively embedded into generated textual states serving as carriers for subsequent reasoning.
These textual carriers provide an additional pathway for accessing visual evidence, receiving substantially greater attention when the same evidence is reactivated.
Building on this insight, we propose \textbf{ViFlow-KV}, a training-free KV eviction framework for multimodal reasoning.
At each eviction step, ViFlow-KV dynamically reallocates each KV head's budget to capture temporal shifts in modality demand, while incorporating visual-anchor signals to estimate the importance of both visual and textual states.
As a result, ViFlow-KV can maintain access to critical visual evidence by retaining fewer original visual states while preserving their textual carriers.
Extensive experiments show that ViFlow-KV consistently outperforms existing methods, retaining full attention performance with a 2k token budget matching the visual input, while achieving up to \textbf{3.74$\times$} throughput speedup.
Our project is available \href{https://github.com/xxhhbbbb/ViFlow-KV}{here}.

\end{abstract}

%% file: sec/1_intro.tex
\section{Introduction}

\label{sec:intro}

Recent Large Multimodal Models (LMMs) have advanced from simple visual perception to multi-step reasoning over complex visual problems~\cite{qwen3vl,internvl3,r1onevision,glm,cosmos3}.
This reasoning paradigm combines dense visual inputs with a continuously growing textual trajectory, substantially increasing the KV cache footprint during inference.
For instance, with a batch size of 8, Qwen3-VL requires approximately 22.5 GiB for the KV cache alone when each sample contains 4K visual tokens and generates a 16K-token reasoning trajectory. 
This memory cost limits batch size and complicates the scalable deployment of long-horizon multimodal reasoning.

To alleviate this bottleneck, KV cache eviction has emerged as an effective approach by selectively retaining important KV states under limited memory budgets.
Early KV cache eviction methods primarily target input-side redundancy of long textual and visual contexts.
Textual methods retain important KV states based on attention patterns and token importance~\cite{snapkv,pyramidkv,adakv,duoattention}, while visual methods further exploit spatial redundancy~\cite{fastv,visionzip,xing2024pyramiddrop,sparsemm} or selectively retain task-relevant visual tokens~\cite{sparsevila,su2026pixel,yang2026visionthink}.
More recently, the emergence of reasoning models has shifted attention toward KV compression during long-horizon generation~\cite{rkv,triattention,guo2026dynamic}. 
Unlike input-side compression, reasoning-oriented eviction must continuously manage newly generated KV states as the reasoning trajectory grows. 
{In multimodal reasoning, this requires managing visual and textual states jointly within a shared cache budget.}

\begin{figure*}[t]
    \centering
    \includegraphics[width=0.96\textwidth]{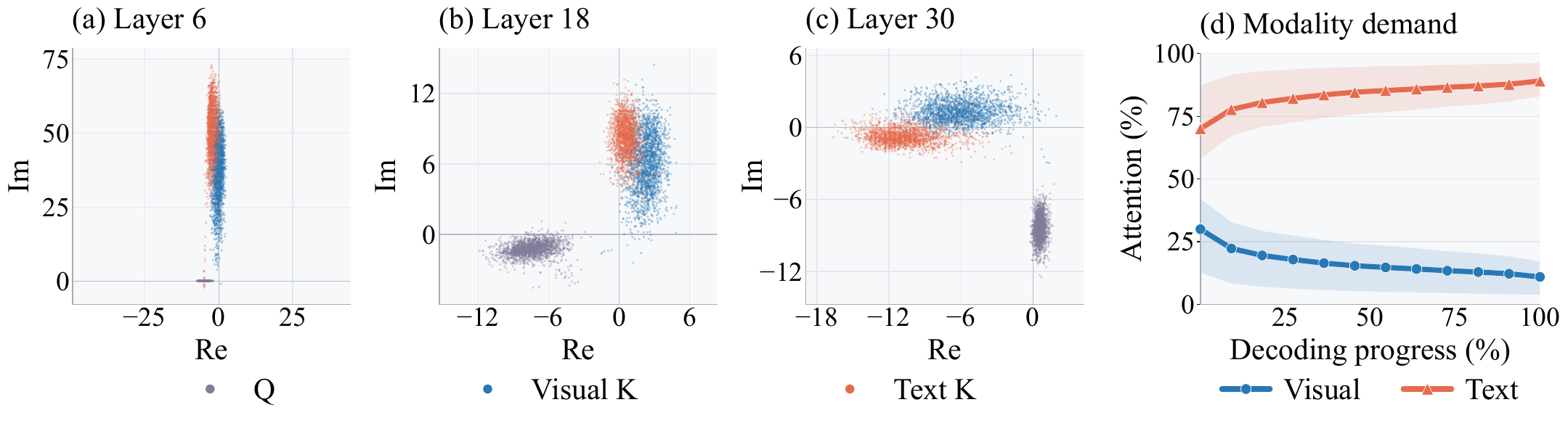}
    \vspace{-0.15in}

    \caption{
        \textbf{Query and Key distributions and evolving modality attention during reasoning.}
        (a--c) Layer-wise distributions of pre-RoPE queries (Q), visual keys, and textual keys in Layers 6, 18, and 30, showing stable query distributions but increasingly distinct visual and textual key representations in deeper layers.
        (d) Relative attention to visual tokens and historical text across 100 MMStar trajectories generated by Qwen3-VL. Visual attention declines during decoding, while historical-text attention increases.
    }
    \label{modal_attention}
    \vspace{-0.15in}
\end{figure*}

Despite this progress, existing methods primarily address input-side visual redundancy or text-oriented reasoning separately, without fully accounting for the interactions between visual and textual states throughout multimodal reasoning.
As shown in Figure~\ref{modal_attention}~(a--c), visual and textual states exhibit markedly different key representation distributions, suggesting that a retention criterion suited to one modality may not transfer reliably to the other.
Beyond this numerical discrepancy, these two modalities play distinct roles during reasoning: visual states are reactivated intermittently, while textual states accumulate throughout the reasoning trajectory.
{As reasoning progresses, it becomes increasingly unclear which visual states remain necessary and how the growing textual states affect the model's reliance on them.}
These observations motivate a key question: \textbf{\textit{how do visual and textual states interact throughout multimodal reasoning}}, and \textbf{\textit{what implications does this interaction have for KV cache eviction}}?

To better understand this interaction, we conduct a fine-grained analysis of cross-modal attention dynamics throughout decoding.
{As illustrated in Figure~\ref{modal_attention}}, the attention to original visual states generally declines as textual states accumulate and exhibit stronger intra-modal similarity.
{However, declining attention to visual states does not necessarily imply diminishing reliance on visual \mbox{evidence}.\linebreak[2] Instead, the way such evidence is accessed may evolve throughout reasoning.}
{As illustrated in Figure~\ref{fig:motivation}, the model first identifies the number of blue particles from the image. When subsequently verifying the count, it attends to both the corresponding visual region and its earlier textual descriptions.}
{We refer to this evolving interaction as \textbf{\textit{\mbox{visual flow}}}, where visual evidence is progressively embedded into generated textual states that serve as carriers for subsequent reasoning.}
{Furthermore, our quantitative analysis shows that these textual carriers exhibit higher key similarity to the corresponding visual states and receive substantially greater attention when the same visual evidence is revisited (Figure~\ref{fig_kk_curve}).}
{This observation suggests that, as reasoning progresses, retaining fewer original visual states while preserving their textual carriers could still allow the model \mbox{to access critical visual evidence.}}

Building on these insights, we propose \textbf{ViFlow-KV}, a visual-flow-guided KV eviction method that jointly adapts budget allocation and importance estimation throughout multimodal reasoning.
{For budget allocation, we introduce Evolving Modality-Demand Allocation (EMDA), which dynamically distributes each KV head's budget between visual and textual states according to evolving modality demands and head-specific preferences.}
{For importance estimation, we introduce Visual-Anchor Importance Estimation (VAIE), which incorporates queries that strongly attend to visual content, providing a visually informed perspective to preserve visual evidence across original visual states and their textual carriers.}
Extensive experiments across six multimodal reasoning benchmarks demonstrate that ViFlow-KV consistently outperforms existing eviction methods.
Notably, ViFlow-KV achieves performance comparable to full-attention baseline at a 2K-token budget matching the input length and achieves up to \textbf{3.74$\times$} throughput speedup under long-horizon reasoning.

Our contributions are summarized as follows:
\textbf{1)} 
We characterize visual flow in multimodal reasoning, revealing how visual evidence extends into textual states and is later revisited across both modalities.
\textbf{2)} We propose ViFlow-KV, a training-free framework that combines evolving modality-demand allocation with visual-anchor importance estimation to enable efficient but accurate reasoning under constrained cache budgets.
\textbf{3)} Extensive experiments show that ViFlow-KV consistently outperforms representative baselines under constrained cache budgets, substantially reducing cache usage with minimal accuracy loss.

%% file: sec/2_motivation.tex
\section{Motivation Analysis}

\subsection{Preliminary}

\begin{figure*}[t]
    \centering
    \includegraphics[width=0.98\textwidth]{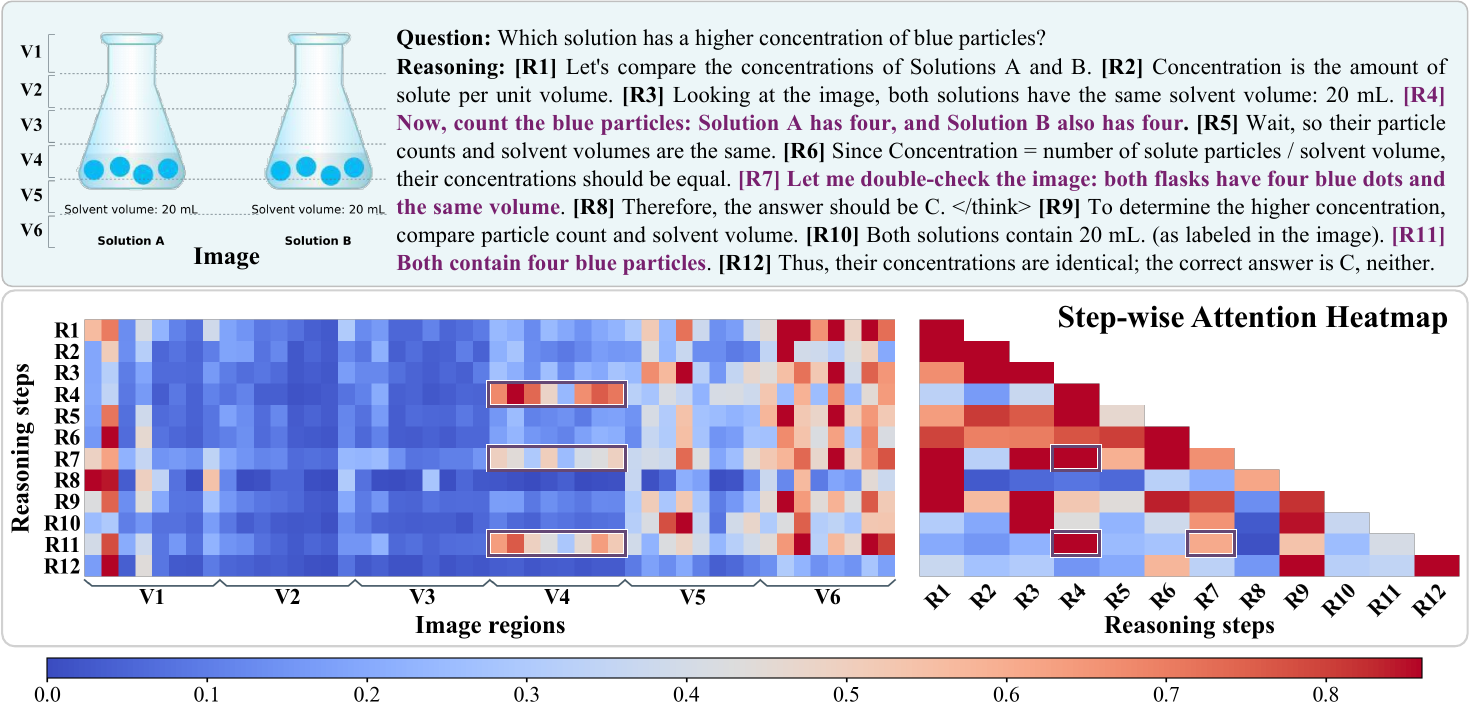}

    \vspace{-0.1in}
    \caption{
    \textbf{Visual flow during multimodal reasoning.}
    In this representative trajectory, R4 identifies the blue-particle count in region V4 (the blue particles in both flasks).
    When R7 double-checks the particle count and solvent volume, it attends to both V4 and R4.
    Later, R11 confirms that both solutions contain four blue particles, attending to V4 together with R4 and R7.
    Boxes highlight key attention patterns linking reasoning steps to visual evidence and earlier textual carriers.
    {Both heatmaps use identical attention aggregation and normalization.}
    }
    \label{fig:motivation}
    \vspace{-0.15in}
\end{figure*}

{We first examine how attention shifts between visual and textual states during reasoning. At decoding step $t$, let $\mathcal V$ and $\mathcal T_t$ index the visual and textual states in the cache, respectively. For head $h$ in layer $l$, the attention weight from query $\mathbf q_t^{l,h}$ to key $\mathbf k_j^{l,h}$ is:}
\begin{equation}
A_{t,j}^{l,h}
=
\frac{
\exp\left(
\langle\mathbf{q}_t^{l,h},\mathbf{k}_j^{l,h}\rangle/\sqrt{d}
\right)
}{
\sum_{u\in\mathcal{V}\cup\mathcal{T}_t}
\exp\left(
\langle\mathbf{q}_t^{l,h},\mathbf{k}_u^{l,h}\rangle/\sqrt{d}
\right)
},
\label{eq:attention}
\end{equation}
{where $d$ is the head dimension. We sum these weights by modality to obtain the visual and textual attention masses:}
\begin{equation}
M_{t,\mathcal V}^{l,h}=\sum_{j\in\mathcal V} A_{t,j}^{l,h},
\qquad
M_{t,\mathcal T}^{l,h}=\sum_{j\in\mathcal T_t} A_{t,j}^{l,h}=1-M_{t,\mathcal V}^{l,h}.
\label{eq:modality_mass}
\end{equation}

As shown in Figure~\ref{modal_attention}{(d)}, visual attention mass gradually declines as the textual context expands during reasoning. 
{Among the tokens that collectively account for 90\% of the attention mass, the proportion of visual tokens decreases from approximately 93\% to 22\%, with distinct temporal dynamics across KV heads (Appendix~\ref{Head-Specific Modality}).}
{However, these modality-level observations alone do not reveal whether the model becomes less reliant on visual evidence or whether visual states can be safely evicted. We therefore trace how the model accesses individual visual facts at different points along the same reasoning trajectory.}

\subsection{Visual Flow In Multimodal Reasoning}

\leavevmode{Figure~\ref{fig:motivation} provides a representative example. At R7 and R11, the model revisits V4 alongside earlier descriptions of the same visual fact. This motivates us to examine how textual states can carry visual evidence.}

\textbf{Visual evidence can contribute to textual state formation during reasoning.}~~
{Let $\mathcal V_e$ denote the visual positions associated with fact $e$ and $g$ the textual position where $\mathcal V_e$ is first activated. In Figure~\ref{fig:motivation}, these correspond to region V4 and a position within R4, respectively. We isolate the contribution of $\mathcal V_e$ to the hidden state at $g$ as follows:}
\begin{equation}
\mathbf{h}_g^{l+1}
=
W_O^l\sum_{j\in\mathcal{V}_e}
A_{g,j}^l\mathbf{v}_j^l
+\mathbf{r}_g^l,
\label{eq:visual_carrier_formation}
\end{equation}
where $W_O^l$ is the attention output projection and $\mathbf{r}_{g}^{l}$ collects other terms from positions outside $\mathcal{V}_e$.
{This contribution affects the next layer's keys and values. Consider the key used for subsequent query matching:}
\begin{equation}
\begin{aligned}
\mathbf{k}_g^{l+1}
&= RoPE(W_K\,h_g^{l+1}, g) \\
&= RoPE\!\left(
W_K\,\!\left[
W_O^l \sum_{j\in\mathcal{V}_e}
A_{g,j}^l \mathbf{v}_j^l+\mathbf{r}_g^l
\right], g\right),
\end{aligned}
\label{eq:visual_to_textual_kv}
\end{equation}
where $W_K$ denotes the key projection.
{Eq.~\eqref{eq:visual_to_textual_kv} identifies a computational pathway through which visual evidence from the attended region can be progressively embedded into generated textual representations.}

\textbf{Visual evidence propagates through successive carriers.}~~
{Once incorporated into textual states, visual evidence becomes accessible through additional textual pathways.
Let $\mathcal{T}_{e,t}$ denote earlier textual positions expressing fact $e$, such as those in R4 and R7 when the model revisits V4 at R11. When $\mathcal{V}_e$ is reactivated at position $t$, we decompose the new state as follows:}
\begin{equation}
\mathbf{h}_t^{l+1}
=
W_O^l\!\left(
\sum_{j\in\mathcal{V}_e} A_{t,j}^l\mathbf{v}_j^l
+
\sum_{g\in\mathcal{T}_{e,t}} A_{t,g}^l\mathbf{v}_g^l
\right)
+\mathbf{r}_t^l,
\label{eq:visual_flow_propagation}
\end{equation}
where $\mathbf{r}_t^l$ collects the remaining terms.
{Compared with Eq.~\eqref{eq:visual_carrier_formation}, Eq.~\eqref{eq:visual_flow_propagation} introduces an additional text-mediated pathway, allowing earlier textual carriers to contribute alongside the original visual states. The resulting textual state can, in turn, serve as a new carrier of the same evidence.}

{\textbf{Quantitative analysis of visual flow.} To assess the consistency of these patterns, we conduct a fine-grained analysis of 100 examples, pairing visual regions with corresponding textual spans in each reasoning trajectory.}
{For each visual region, we group textual spans by whether they describe the corresponding visual fact (\emph{Matched}), other visual facts (\emph{Unmatched}), or no visual facts (\emph{Non-visual}).}
{To examine textual carrier formation (Eq.~\eqref{eq:visual_to_textual_kv}), we measure cosine similarity between the pre-RoPE keys of each visual region and each text group. To examine how textual carriers are attended to during visual reactivation (Eq.~\eqref{eq:visual_flow_propagation}), we compare mean per-token attention across the three text groups for queries above a given visual activation threshold.}
More details are provided in Appendix~\ref{app:annotation}. 

\begin{figure}[t]
    \centering
    
    \includegraphics[width=0.98\linewidth]{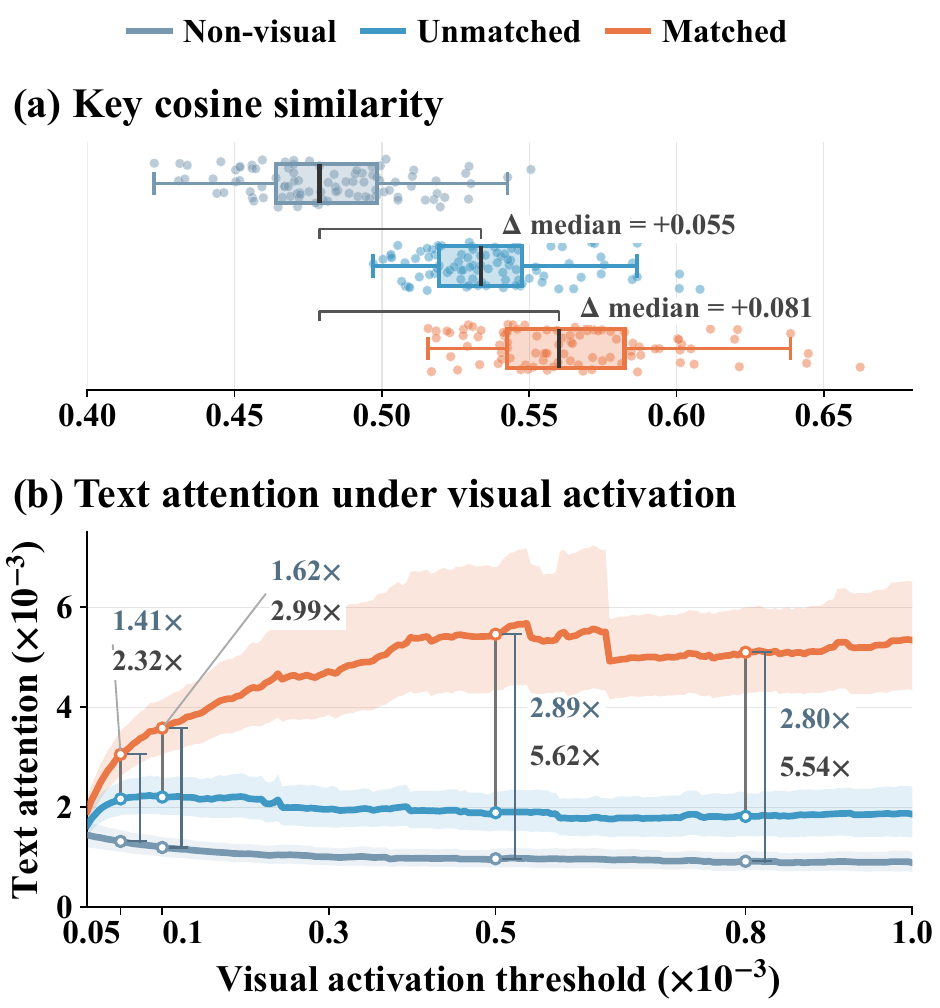}
    \vspace{-0.1in}
    \caption{
    Visual evidence forms textual carriers and propagates through joint reasoning.
    (a) Matched textual states show higher key similarity to the corresponding visual states than other states.
    (b) Stronger visual activation is accompanied by substantially higher attention to matched textual states.
    }
    
    \label{fig_kk_curve}
    \vspace{-0.15in}
\end{figure}

{In Figure~\ref{fig_kk_curve}(a), median key similarity is highest for matched states (\(0.56\)), exceeding that for unmatched and non-visual states by \(0.055\) and \(0.081\), respectively.}
{In Figure~\ref{fig_kk_curve}(b), matched textual states consistently receive greater attention across visual activation thresholds. At the highest threshold, they receive \textbf{2.80$\times$} and \textbf{5.54$\times$} as much attention as unmatched and non-visual states, respectively.}
{When visual attention exceeds \(5\times10^{-4}\), matched textual carriers receive an average attention above \(5\times10^{-3}\), indicating substantial engagement during visual reactivation.}
{As reasoning progresses, accumulated textual carriers can become dominant pathways for accessing visual evidence.}
{In Figure~\ref{fig:motivation}, for example, both R7 and R11 attend more strongly to the textual carrier R4 than to V4.}
{Overall, \textbf{\textit{visual flow}} opens up a new opportunity for KV cache compression: retaining fewer original visual states while preserving their textual carriers can maintain access to critical visual evidence. The evolving roles of visual and textual states thus motivate jointly adapting cache allocation and importance estimation throughout reasoning.}

%% file: sec/3_method.tex
\section{ViFlow-KV}

\begin{figure*}[t]
    \centering
    \includegraphics[width=0.98\textwidth]{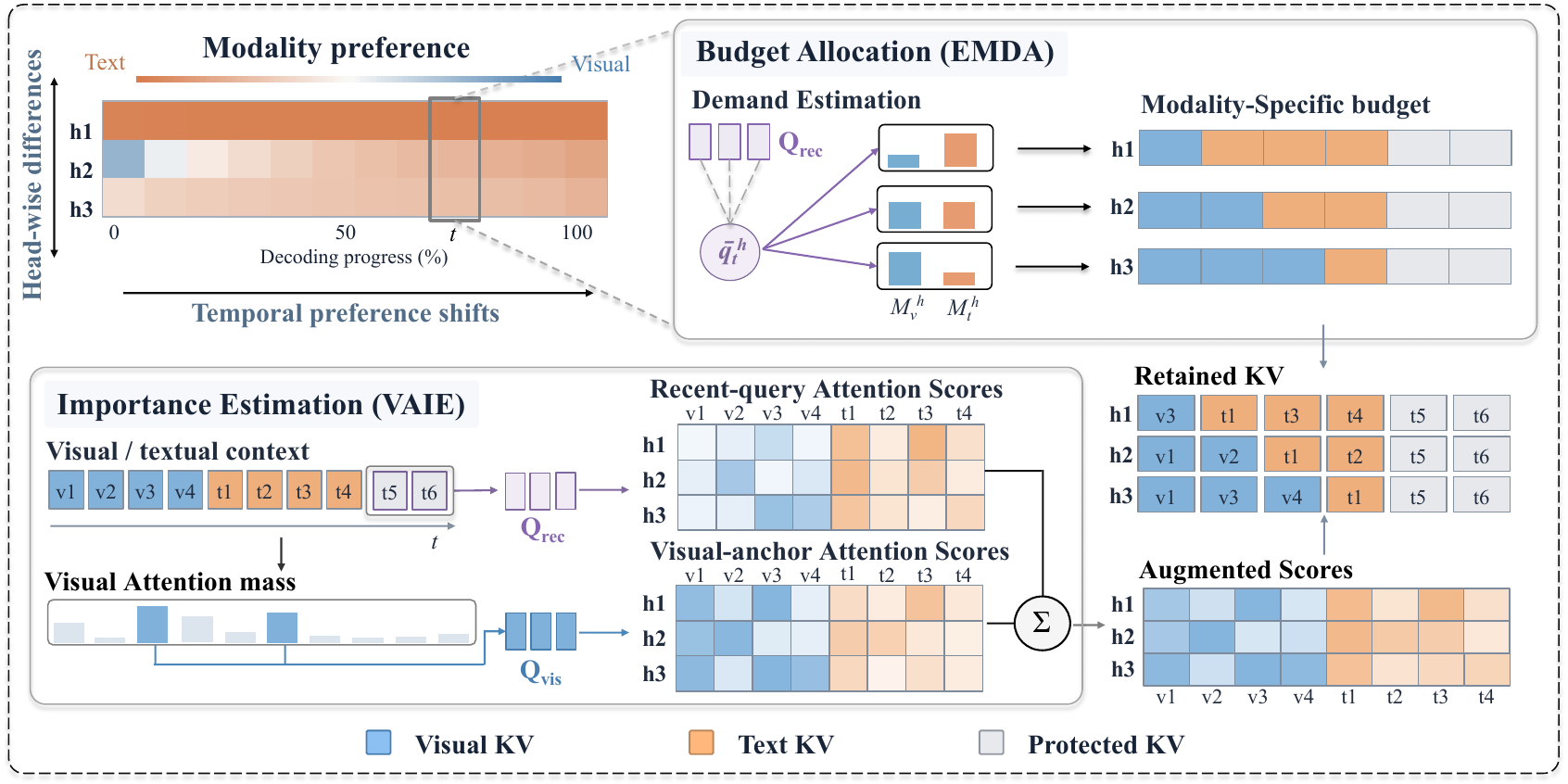}
    \vspace{-0.1in}
    \caption{
    \textbf{Overview of ViFlow-KV.}
    EMDA dynamically allocates modality-specific KV budgets for each head according to evolving visual and textual demand, while VAIE combines recent-query and visual-anchor signals to estimate the importance of historical states.
    The resulting modality budgets and augmented importance scores are jointly used for budget-constrained KV selection.
    }
    \label{fig:viflow}
    \vspace{-0.1in}
\end{figure*}

\subsection{Overview}

Motivated by the visual flow identified above, we propose \textbf{ViFlow-KV}, a training-free KV eviction framework for multimodal reasoning. 
As shown in Figure~\ref{fig:viflow}, ViFlow-KV comprises two complementary components: Evolving Modality-Demand Allocation (EMDA) and Visual-Anchor Importance Estimation (VAIE). 
Specifically, at each eviction step, EMDA allocates each KV head's budget according to temporal shifts in modality demand and head-specific preferences, while VAIE selects visually intensive reasoning states as anchors and incorporates their queries into importance estimation.
We describe both components below.

\subsection{KV Eviction Formulation}

Following window-based KV eviction methods for reasoning~\cite{rkv,triattention}, ViFlow-KV checks the cache every $W$ decoding steps and performs eviction when it exceeds the retention budget $B$.
For clarity, we omit the layer index in this section.
For each head $h$, the $r$ most recent positions are protected to preserve local reasoning context, denoted by $\mathcal{R}_t^h$.
The remaining historical candidates are:
\begin{equation}
\mathcal{H}_t^h
=
\mathcal{C}_t^h\setminus\mathcal{R}_t^h
=
\mathcal{V}_t^h\cup\mathcal{T}_t^h,
\end{equation}
where $\mathcal{C}_t^h$ denotes all cached positions, $\mathcal{V}_t^h$ and $\mathcal{T}_t^h$ denote visual and textual states, respectively.
Under modality-agnostic allocation, all historical candidates share the retention budget $B-r$.
Following R-KV~\cite{rkv}, we aggregate attention from recent queries
$\mathcal{Q}_{t,\mathrm{rec}}^h
=\{\mathbf q_i^h\mid i\in\mathcal{R}_t^h\}$
as $A_{t,j}^{h,\mathrm{rec}}$.
The retention score and selected cache are computed as:
\begin{equation}
\begin{gathered}
\Phi_{t,j}^h
= \lambda A_{t,j}^{h,\mathrm{rec}}
- (1-\lambda)\rho_{t,j}^h,
\\
\mathcal{S}_t^h
= \mathcal{R}_t^h
\cup \operatorname{TopK}_{B-r}
\left(\mathcal{H}_t^h;\Phi_{t,\cdot}^h\right),
\end{gathered}
\label{eq:rkv_selection}
\end{equation}
where $\rho_{t,j}^{h}$ denotes key-similarity redundancy and
$\lambda$ balances importance and redundancy.
ViFlow-KV adapts both components to visual flow: EMDA allocates the retention budget across modalities, while VAIE incorporates importance signals from both recent and visual-anchor queries into $A_{t,j}^{h,\mathrm{aug}}$, yielding:
\begingroup
\setlength{\jot}{1.5pt}
\medmuskip=3mu
\thickmuskip=4mu
\begin{gather}
\Phi_{t,j}^h
=\lambda A_{t,j}^{h,\mathrm{aug}}-(1-\lambda)\rho_{t,j}^h,
\label{eq:viflow_selection}\\
\mathcal{S}_t^h
=\mathcal{R}_t^h
\cup\operatorname{TopK}_{B_{t,\mathcal V}^h}\left(\mathcal{V}_t^h;\Phi_{t,\cdot}^h\right)
\cup\operatorname{TopK}_{B_{t,\mathcal T}^h}\left(\mathcal{T}_t^h;\Phi_{t,\cdot}^h\right),\notag
\end{gather}
\endgroup
where
$B_{t,\mathcal V}^h+B_{t,\mathcal T}^h=B-r$.
The two components are detailed in the following subsections.

\subsection{Evolving Modality-Demand Allocation}

Existing KV eviction methods typically adopt fixed budget allocation~\cite{sparsemm, pyramidkv} or modality-agnostic allocation~\cite{adakv}.
However, visual flow reveals that modality demands evolve throughout reasoning and vary across attention heads (see Appendix~\ref{Head-Specific Modality}), consistent with previous observations~\cite{kang2025your,wu2025retrieval}.
These temporal and head-specific variations motivate EMDA to dynamically allocate the historical budget across modalities for each KV head at every eviction step.

Motivated by the more concentrated distribution of pre-RoPE queries~\cite{triattention,luo2026future}, EMDA estimates the current modality demand using a centroid query.
Specifically, we compute the center of $r$ most recent queries in pre-RoPE space and rotate it to the current position $t$:
\begin{equation}
\bar{\mathbf q}_{t,\mathrm{pre}}^{h}
=
\frac{1}{r}
\sum_{i\in\mathcal R_t^h}
\mathbf q_{i,\mathrm{pre}}^{h},
\quad
\widehat{\mathbf q}_{t}^{h}
=
\operatorname{RoPE}
\left(
\bar{\mathbf q}_{t,\mathrm{pre}}^{h}, t
\right).
\label{eq:emda_query}
\end{equation}
Using this centroid query, we compute attention scores $\widehat{A}_{t,j}^{h}$ over the cached keys and aggregate them by modality to obtain $\widehat{M}_{t,\mathcal V}^{h} = \sum_{j\in\mathcal V_t^h}\widehat{A}_{t,j}^{h}$ and $\widehat{M}_{t,\mathcal T}^{h} = \sum_{j\in\mathcal T_t^h}\widehat{A}_{t,j}^{h}$. 
These attention masses serve as lightweight proxies for the relative demands of the two modalities. Accordingly, EMDA allocates the historical KV budget as:
\begingroup
\medmuskip=2mu
\thickmuskip=3mu
\begin{equation}
B_{t,\mathcal V}^{h}
=
(B-r)
\frac{\widehat{M}_{t,\mathcal V}^{h}}
{\widehat{M}_{t,\mathcal V}^{h}
+\widehat{M}_{t,\mathcal T}^{h}},
\;
B_{t,\mathcal T}^{h}
=
B-r-B_{t,\mathcal V}^{h}.
\label{eq:emda_budget}
\end{equation}
\endgroup
This allocation dynamically adapts the historical budget to the relative visual and textual demands of each head at every eviction step. In doing so, EMDA captures both head-specific modality preferences and temporal shifts in these preferences throughout reasoning.

\begin{table*}[t]

\centering
\small

\caption{\textbf{Main results under aggressive cache budgets (Qwen3-VL-4B Thinking).}
We compare ViFlow-KV with prior representative methods across six multimodal reasoning benchmarks.
$B$ denotes the per-head KV cache budget.
Avg.\ is the average performance across six benchmarks and Rec.\ denotes performance recovery relative to FullKV performance.
}
\vspace{-0.1in}
\label{tab:viflow_main_results}

\small
\setlength{\tabcolsep}{2.2pt}
\renewcommand{\arraystretch}{1.05}
\setlength{\aboverulesep}{1.5pt}
\setlength{\belowrulesep}{1.5pt}
\begin{tabular}{w{c}{42pt}|w{l}{45pt}*{6}{w{c}{45pt}}*{2}{w{c}{40pt}}}
\toprule
$B$ & \textbf{Method} & \textbf{MMStar} & \textbf{MathVista} &
\textbf{CharXiv RQ} & \textbf{MMVet} & \textbf{MMMU} &
\textbf{MMr-Life} & \textbf{Avg.} & \textbf{Rec.} \\
\midrule

\rowcolor{black!4}
\cellcolor{white} & FullKV & \makebox[27pt][r]{70.80} & \makebox[27pt][r]{78.80} & \makebox[27pt][r]{53.80} & \makebox[27pt][r]{65.78} & \makebox[27pt][r]{65.22} & \makebox[27pt][r]{32.20} & \makebox[27pt][r]{61.10} & \makebox[27pt][r]{100.00} \\

\midrule
\multirow{4}{*}{256} & SnapKV  & \makebox[27pt][r]{52.40} & \makebox[27pt][r]{48.30} & \makebox[27pt][r]{23.20} & \makebox[27pt][r]{51.93} & \makebox[27pt][r]{31.11} & \makebox[27pt][r]{9.27}  & \makebox[27pt][r]{36.04} & \makebox[27pt][r]{58.99} \\
& R-KV    & \makebox[27pt][r]{52.60} & \makebox[27pt][r]{51.60} & \makebox[27pt][r]{26.90} & \makebox[27pt][r]{50.23} & \makebox[27pt][r]{29.33} & \makebox[27pt][r]{8.78}  & \makebox[27pt][r]{36.57} & \makebox[27pt][r]{59.85} \\
& Ada-RKV & \makebox[27pt][r]{52.30} & \makebox[27pt][r]{51.10} & \makebox[27pt][r]{24.70} & \makebox[27pt][r]{50.60} & \makebox[27pt][r]{28.22} & \makebox[27pt][r]{13.17} & \makebox[27pt][r]{36.68} & \makebox[27pt][r]{60.03} \\
\rowcolor{cvprblue!10}
\cellcolor{white} & \textbf{ViFlow-KV} & \makebox[27pt][r]{\textbf{55.47}} & \makebox[27pt][r]{\textbf{55.40}} &
\makebox[27pt][r]{\textbf{28.80}} & \makebox[27pt][r]{\textbf{54.68}} & \makebox[27pt][r]{\textbf{32.44}} &
\makebox[27pt][r]{\textbf{21.95}} & \makebox[27pt][r]{\textbf{41.46}} & \makebox[27pt][r]{\textbf{67.86}} \\

\midrule
\multirow{4}{*}{512} & SnapKV  & \makebox[27pt][r]{59.53} & \makebox[27pt][r]{60.50} & \makebox[27pt][r]{34.70} & \makebox[27pt][r]{59.27} & \makebox[27pt][r]{39.67} & \makebox[27pt][r]{17.07} & \makebox[27pt][r]{45.12} & \makebox[27pt][r]{73.85} \\
& R-KV    & \makebox[27pt][r]{59.20} & \makebox[27pt][r]{62.20} & \makebox[27pt][r]{34.80} & \makebox[27pt][r]{57.43} & \makebox[27pt][r]{40.89} & \makebox[27pt][r]{20.98} & \makebox[27pt][r]{45.92} & \makebox[27pt][r]{75.16} \\
& Ada-RKV & \makebox[27pt][r]{60.27} & \makebox[27pt][r]{62.00} & \makebox[27pt][r]{33.90} & \makebox[27pt][r]{54.86} & \makebox[27pt][r]{41.11} & \makebox[27pt][r]{18.54} & \makebox[27pt][r]{45.11} & \makebox[27pt][r]{73.83} \\
\rowcolor{cvprblue!10}
\cellcolor{white} & \textbf{ViFlow-KV} & \makebox[27pt][r]{\textbf{63.93}} & \makebox[27pt][r]{\textbf{66.60}} &
\makebox[27pt][r]{\textbf{40.20}} & \makebox[27pt][r]{\textbf{62.89}} & \makebox[27pt][r]{\textbf{46.78}} &
\makebox[27pt][r]{\textbf{25.37}} & \makebox[27pt][r]{\textbf{50.96}} & \makebox[27pt][r]{\textbf{83.40}} \\

\midrule
\multirow{4}{*}{1,024} & SnapKV  & \makebox[27pt][r]{65.13} & \makebox[27pt][r]{68.20} & \makebox[27pt][r]{44.00} & \makebox[27pt][r]{63.72} & \makebox[27pt][r]{47.33} & \makebox[27pt][r]{26.83} & \makebox[27pt][r]{52.54} & \makebox[27pt][r]{85.99} \\
& R-KV    & \makebox[27pt][r]{65.80} & \makebox[27pt][r]{68.90} & \makebox[27pt][r]{43.60} & \makebox[27pt][r]{61.06} & \makebox[27pt][r]{50.44} & \makebox[27pt][r]{21.95} & \makebox[27pt][r]{51.96} & \makebox[27pt][r]{85.04} \\
& Ada-RKV & \makebox[27pt][r]{66.33} & \makebox[27pt][r]{71.20} & \makebox[27pt][r]{44.50} & \makebox[27pt][r]{60.96} & \makebox[27pt][r]{52.11} & \makebox[27pt][r]{23.41} & \makebox[27pt][r]{53.09} & \makebox[27pt][r]{86.89} \\
\rowcolor{cvprblue!10}
\cellcolor{white} & \textbf{ViFlow-KV} & \makebox[27pt][r]{\textbf{67.87}} & \makebox[27pt][r]{\textbf{73.40}} &
\makebox[27pt][r]{\textbf{45.80}} & \makebox[27pt][r]{\textbf{64.54}} & \makebox[27pt][r]{\textbf{54.89}} &
\makebox[27pt][r]{\textbf{27.80}} & \makebox[27pt][r]{\textbf{55.72}} & \makebox[27pt][r]{\textbf{91.19}} \\

\midrule
\multirow{4}{*}{2,048} & SnapKV  & \makebox[27pt][r]{69.87} & \makebox[27pt][r]{74.10} & \makebox[27pt][r]{51.40} & \makebox[27pt][r]{63.89} & \makebox[27pt][r]{56.44} & \makebox[27pt][r]{26.83} & \makebox[27pt][r]{57.09} & \makebox[27pt][r]{93.44} \\
& R-KV    & \makebox[27pt][r]{70.67} & \makebox[27pt][r]{76.00} & \makebox[27pt][r]{50.70} & \makebox[27pt][r]{61.10} & \makebox[27pt][r]{61.37} & \makebox[27pt][r]{22.44} & \makebox[27pt][r]{57.05} & \makebox[27pt][r]{93.37} \\
& Ada-RKV & \makebox[27pt][r]{70.47} & \makebox[27pt][r]{75.80} & \makebox[27pt][r]{51.80} & \makebox[27pt][r]{61.79} & \makebox[27pt][r]{61.00} & \makebox[27pt][r]{24.39} & \makebox[27pt][r]{57.54} & \makebox[27pt][r]{94.17} \\
\rowcolor{cvprblue!10}
\cellcolor{white} & \textbf{ViFlow-KV} & \makebox[27pt][r]{\textbf{71.47}} & \makebox[27pt][r]{\textbf{78.00}} &
\makebox[27pt][r]{\textbf{53.30}} & \makebox[27pt][r]{\textbf{64.50}} & \makebox[27pt][r]{\textbf{62.11}} &
\makebox[27pt][r]{\textbf{31.22}} & \makebox[27pt][r]{\textbf{60.10}} & \makebox[27pt][r]{\textbf{98.36}} \\

\bottomrule
\end{tabular}
\vspace{-0.1in}
\end{table*}

\subsection{Visual-Anchor Importance Estimation}

Given the modality-specific budgets, the remaining challenge is to identify which historical states should be retained.
{As shown in Figure~\ref{fig_kk_curve}, queries that strongly attend to visual evidence also tend to assign greater attention to its corresponding textual carriers. These queries provide a visually informed perspective for identifying important states across both modalities. We therefore introduce Visual-Anchor Importance Estimation (VAIE).}

Specifically, at each eviction step, VAIE {selects reasoning positions with high visual attention as visual anchors.}
To mitigate individual head preferences~\cite{wan2025only,kang2025see}, we average visual attention mass across heads within each layer and select the top-$m$ positions from current window $W$:
\begin{equation}
\bar{M}_{\tau,\mathcal V}
=
\frac{1}{H}
\sum_{h=1}^{H} M_{\tau,\mathcal V}^{h},
\quad
\mathcal A_{t,\mathrm{vis}}
=
\operatorname{TopK}_{m}
\left(
\bar{M}_{\tau,\mathcal V}
\right),
\label{eq:visual_anchor}
\end{equation}
where $H$ denotes the number of attention heads.
The corresponding queries form the visual-anchor query set
$\mathcal Q_{t,\mathrm{vis}}^{h}
=
\{\mathbf q_{\tau}^{h}\mid
\tau\in\mathcal A_{t,\mathrm{vis}}\}$.
Using the recent query set in Eq.~\eqref{eq:rkv_selection} and the visual-anchor query set, we compute the attention scores $A_{t,j}^{h,\mathrm{rec}}$ and $A_{t,j}^{h,\mathrm{vis}}$, and equally fuse them as:
\begin{equation}
A_{t,j}^{h,\mathrm{aug}}
=
\frac{
A_{t,j}^{h,\mathrm{rec}}
+
A_{t,j}^{h,\mathrm{vis}}
}{2}.
\label{eq:vaie_fusion}
\end{equation}
The fused score $A_{t,j}^{h,\mathrm{aug}}$ is used in
Eq.~\eqref{eq:viflow_selection}, while the redundancy term remains
unchanged.
This fusion allows token importance to reflect both current
reasoning and visually grounded evidence that remains relevant to later reasoning.

%% file: sec/4_experiments.tex
\section{Experiments}

\subsection{Experimental Setup}

To evaluate ViFlow-KV on general multimodal reasoning, we conduct experiments on six widely adopted benchmarks~\cite{mathvista,mmvet,mmstar,mmmu,mmrlife,charxiv} and compare against SnapKV~\cite{snapkv}, R-KV~\cite{rkv}, and Ada-KV~\cite{adakv}.
Among these benchmarks, MMMU and MMr-Life involve multi-image inputs, while the others primarily evaluate single-image reasoning.
SnapKV and R-KV are representative importance-based eviction methods that use uniform cache budgets across attention heads, while Ada-KV dynamically reallocates budgets based on the current context. 
However, Ada-KV does not explicitly account for the temporal shifts in modality demand for visual and textual states during multimodal reasoning.
All methods use the same cache budget and eviction schedule.
We set the protected recent positions, visual anchors, and generation window to $r=8$, $m=8$, and $W=128$, respectively, with $\lambda=0.1$.

\subsection{Main Results}

We evaluate methods under four constrained cache budgets.
Each image is standardized to 2,048 visual tokens, matching the largest budget and ensuring that any subsequent text generation triggers eviction.
Thus, in the single-image setting, even at $B=2,048$, the cache can only accommodate the visual input, leaving no additional capacity for reasoning states. 
Strong performance under this budget demonstrates the ability to sustain long-horizon reasoning without expanding the cache beyond the visual input size.

As shown in Table~\ref{tab:viflow_main_results}, ViFlow-KV consistently outperforms existing methods across all four cache budgets, improving the six-benchmark average over the strongest baseline by 3.75 points. 
The gains are particularly pronounced under aggressive compression, reaching 4.78 and 5.04 points at budgets of 256 and 512, respectively.
At $B=2,048$, matching the input visual tokens, ViFlow-KV recovers 98.36\% of FullKV performance, increasing to 99.29\% on the four single-image benchmarks, with a gap of only 0.48 points to FullKV. 
Although MMMU and MMr-Life impose stricter compression due to their multi-image inputs, ViFlow-KV remains the strongest eviction method on both benchmarks. 
This result suggests that ViFlow-KV can sustain near-FullKV performance while keeping cache within the visual-input footprint independent of reasoning length, offering a promising direction for memory-efficient long-horizon multimodal reasoning.

\begin{table*}[t]
\centering
\caption{\textbf{System efficiency under long-horizon generation.}
We consider two settings: 
(1) all methods use the maximum batch size supported by FullKV; and (2) each eviction method uses its own maximum supported batch size.
We report end-to-end latency and throughput, including KV eviction overhead. 
Speedup is calculated relative to FullKV within each workload.}
    \vspace{-0.05in}
\label{tab:efficiency}
\small
\setlength{\tabcolsep}{2pt}
\renewcommand{\arraystretch}{1.05}

\begin{tabular}{@{}lccccccccc@{}}
\toprule
\multirow{2}{*}{\textbf{Method}} &
\multirow{2}{*}{\textbf{Budget}} &
\multicolumn{4}{c}{\textbf{Input: 2K visual + 512 text; Output: 8K tokens}} &
\multicolumn{4}{c}{\textbf{Input: 4K visual + 512 text; Output: 16K tokens}} \\
\cmidrule(lr){3-6}\cmidrule(lr){7-10}
& &
\textbf{Batch} &
\textbf{Latency (s)} $\downarrow$ &
\textbf{Throughput (tok/s)} $\uparrow$ &
\textbf{Speedup} $\uparrow$ &
\textbf{Batch} &
\textbf{Latency (s)} $\downarrow$ &
\textbf{Throughput (tok/s)} $\uparrow$ &
\textbf{Speedup} $\uparrow$ \\
\midrule
FullKV & Full
& 42 & 325.66 & 1,057.0 & 1.00$\times$
& 21 & 598.47 & 574.9 & 1.00$\times$ \\
R-KV & 2,048
& 42 & 222.31 & 1,547.7 & 1.46$\times$
& 21 & 332.91 & 1,033.5 & 1.80$\times$ \\
\rowcolor{lightblue}
\textbf{ViFlow-KV} & \textbf{2,048}
& \textbf{42} & \textbf{230.36}
& \textbf{1,493.6} & \textbf{1.41$\times$}
& \textbf{21} & \textbf{341.41}
& \textbf{1,007.8} & \textbf{1.75$\times$} \\
\midrule
R-KV & 2,048
& 139 & 526.50 & 2,162.8 & 2.05$\times$
& 138 & 1,063.22 & 2,126.6 & 3.70$\times$ \\
\rowcolor{lightblue}
\textbf{ViFlow-KV} & \textbf{2,048}
& \textbf{127} & \textbf{477.21}
& \textbf{2,180.1} & \textbf{2.06$\times$}
& \textbf{127} & \textbf{966.75}
& \textbf{2,152.3} & \textbf{3.74$\times$} \\
\bottomrule
\end{tabular}
\vspace{-0.1in}

\end{table*}

The consistent gains also highlight the limitations of existing eviction strategies. 
SnapKV and R-KV rely on importance-based selection under fixed per-head budgets, but overlook evolving visual--textual interactions. 
Ada-RKV redistributes budgets across heads to capture head-wise demand differences, but introduces unequal per-head cache lengths and requires variable-length attention. 
Despite this added flexibility, its gains over R-KV remain inconsistent. 
In contrast, ViFlow-KV does not rely on cross-head budget redistribution, but consistently outperforms Ada-RKV across all four budgets.
Overall, ViFlow-KV achieves more consistent performance by preserving visual evidence across its evolving visual and textual carriers.

\begin{table}[t]

    \centering
\renewcommand{\arraystretch}{1.05}
    \caption{\textbf{Ablation study of ViFlow-KV under a 512-token KV cache budget.}
    We analyze the effect of different components used for ViFlow-KV on MMStar, CharXiv RQ, and MathVista.
    Avg.\ denotes the unweighted average across the three benchmarks.}
        \small
        \vspace{-0.05in}

    \setlength{\tabcolsep}{2.2pt}
    \begin{tabular}{lcccccc}
        \toprule
        Variant & EMDA & VAIE & MMStar & CXiv RQ & MVista & Avg. \\
        \midrule
        \textbf{Baseline}  & \xmark & \xmark & 59.20 & 34.80 & 62.20 & 52.07 \\
        $+$ EMDA  & \cmark & \xmark & 61.93 & 39.40 & 64.10 & 55.14 \\
        $+$ VAIE  & \xmark & \cmark & 60.33 & 39.90 & 64.60 & 54.94 \\
        \rowcolor{lightblue}
        \textbf{ViFlow-KV} & \cmark & \cmark & \textbf{63.93} & \textbf{40.20} & \textbf{66.60} & \textbf{56.91} \\
        \bottomrule
    \end{tabular}

    \label{tab:component_ablation}
    \vspace{-0.05in}
\end{table}

\subsection{Efficiency Analysis}
We evaluate the system efficiency of ViFlow-KV under two long-horizon multimodal generation workloads and two batch-size settings.  
Specifically, we consider (1) the maximum batch size supported by FullKV and (2) each eviction method's maximum supported batch size.
As shown in Table~\ref{tab:efficiency}, reasoning-oriented KV eviction substantially improves inference efficiency over FullKV, benefiting from both reduced memory consumption per sample and increased batch parallelism.
Compared with R-KV, ViFlow-KV achieves comparable throughput at matched batch sizes and slightly higher throughput under maximum-batch evaluation, indicating that its additional components introduce negligible computational overhead.
Overall, ViFlow-KV maintains near-FullKV accuracy while improving inference efficiency under aggressive cache compression. 
Notably, it could achieve up to \textbf{3.74$\times$} max throughput speedup with a 4K visual-token input, demonstrating its efficiency in long-horizon multimodal reasoning.

\begin{table}[t]
    \centering
    \caption{\textbf{Comparison with modality-aware eviction methods under different KV cache budgets.}
    Acc. denotes the average accuracy across three benchmarks, and Gen. denotes the average number of generated tokens.
    The best eviction result under each budget is shown in bold.
    }
    \vspace{-0.05in}
    \small
    \setlength{\tabcolsep}{4pt}
    \renewcommand{\arraystretch}{1.05}
    \begin{tabular}{lccccc}
        \toprule
        Method & MMStar & MVista & CXiv RQ & Acc. (\%) & Gen. \\
        \midrule
        \multicolumn{6}{c}{$B$ = 512} \\
        \midrule
        SparseMM & 61.27 & 62.60 & 26.30 & 50.06 & 7,916 \\
        MadaKV & 53.73 & 54.30 & 24.60 & 44.21 & 5,164 \\
        R-KV & 59.20 & 62.20 & 34.80 & 52.07 & 2,910 \\
        \rowcolor{lightblue}
        \textbf{ViFlow-KV} & \textbf{63.93} & \textbf{66.60} & \textbf{40.20} & \textbf{56.91} & \textbf{2,623} \\
        \midrule
        \multicolumn{6}{c}{$B$ = 2,048} \\
        \midrule
        SparseMM & 66.93 & 71.70 & 41.30 & 59.98 & 5,421 \\
        MadaKV & 66.47 & 70.10 & 45.00 & 60.52 & 3,440 \\
        R-KV & 70.67 & 76.00 & 50.70 & 65.79 & 2,635 \\
        \rowcolor{lightblue}
        \textbf{ViFlow-KV} & \textbf{71.47} & \textbf{78.00} & \textbf{53.30} & \textbf{67.59} & \textbf{2,522} \\
        \bottomrule
    \end{tabular}
            \vspace{-0.05in}
    \label{tab:modality_aware_comparison}
\end{table}

\subsection{Ablation Study}

We conduct component ablations at $B=512$, where the constrained cache budget makes eviction decisions more consequential.
As shown in Table~\ref{tab:component_ablation}, EMDA and VAIE independently improve the baseline by 3.07 and 2.87 points on average, respectively.
Combining both components raises the average score from 52.07 to 56.91, achieving the best results across all three benchmarks.
{These results demonstrate that EMDA and VAIE complement each other by capturing evolving modality demands and preserving visual evidence across evolving carriers.}
{Further ablations on CharXiv RQ (Appendix~\ref{app:fine_grained_ablations}) show that freezing the initial per-head budget ratios reduces accuracy by 6.70 points. Moreover, random or uniformly spaced anchors underperform even the variant without VAIE, highlighting the importance of selecting anchors based on visual attention.}

\begin{table*}[t]
    \centering
    \caption{\textbf{Generalization across model scales and architectures under a 512-token KV cache budget.}
    We evaluate ViFlow-KV across different model scales and architectures.
    R-KV~\cite{rkv} is included for comparison.
    Avg.\ denotes the average performance across four benchmarks, and Rec.\ denotes performance recovery relative to FullKV.
    The best eviction result is shown in bold.}
    \vspace{-0.15in}
    \label{tab:model_generalization}
    \small
    \setlength{\tabcolsep}{5pt}
    \renewcommand{\arraystretch}{1.05}
    
    \begin{tabular}{l*{12}{c}}
        \toprule
        \multirow{2}{*}{\textbf{Method}}
        & \multicolumn{6}{c}{\textbf{Qwen3-VL-8B-Thinking}}
        & \multicolumn{6}{c}{\textbf{InternVL-3.5-8B-Thinking}} \\
        \cmidrule(lr){2-7}\cmidrule(lr){8-13}
        & MMStar & CXiv RQ & MVista & MMrL & Avg. & Rec.
        & MMStar & CXiv RQ & MVista & MMrL & Avg. & Rec. \\
        \midrule
        FullKV
        & 74.93 & 52.60 & 79.20 & 32.68 & 59.85 & 100.00
        & 66.40 & 46.10 & 77.50 & 23.90 & 53.48 & 100.00 \\
        R-KV
        & 64.53 & 38.60 & 67.70 & 24.88 & 48.93 & 81.75
        & 65.73 & 40.30 & 65.90 & 22.93 & 48.72 & 91.10 \\
        \rowcolor{lightblue}
        \textbf{ViFlow-KV}
        & \textbf{68.73} & \textbf{41.60}
        & \textbf{72.60} & \textbf{26.34}
        & \textbf{52.32} & \textbf{87.42}
        & \textbf{66.00} & \textbf{43.30}
        & \textbf{70.90} & \textbf{24.88}
        & \textbf{51.27} & \textbf{95.87} \\
        \bottomrule
    \end{tabular}
    \vspace{-0.15in}
\end{table*}

\subsection{Further Analysis and Case Study of Visual Evidence Retention}

To further investigate visual-flow-guided retention, we compare ViFlow-KV with modality-aware input-side compression methods, including SparseMM~\cite{sparsemm} and MadaKV~\cite{li2025madakv}. 
To enable a fair comparison, we extend their input-side budget allocation strategies to reasoning-time eviction, keeping the initial modality-specific budget ratio fixed throughout decoding under the same eviction schedule.
We report both reasoning performance and average generated length.
As shown in Table~\ref{tab:modality_aware_comparison}, ViFlow-KV consistently outperforms both methods under all settings. 
It also produces substantially shorter reasoning trajectories.

To understand these differences, we further analyze reasoning trajectories and track the retention of visual tokens and visually grounded textual states across SparseMM, R-KV, and ViFlow-KV. 
As shown in Figure~\ref{fig:case}, SparseMM allocates larger budgets to original visual tokens, but leaving insufficient capacity for their textual carriers and causing repeated visual verification.
R-KV retains some visually grounded textual states but does not specifically preserve them, eventually losing critical visual information and producing incorrect answers. 
{In contrast, ViFlow-KV progressively retains fewer visual tokens while preserving a substantially larger fraction of visually related textual states.}
These results highlight the importance of preserving visual information across its evolving textual carriers rather than relying solely on original visual tokens.

\subsection{Generalization across different LMMs}
We evaluate LMMs from different families and scales to assess ViFlow-KV's generalization.
As indicated in Table~\ref{tab:model_generalization}, ViFlow-KV consistently outperforms R-KV across both model scales and architectures.
Under a 512-token budget, ViFlow-KV improves average performance over R-KV by 3.39 points on Qwen3-VL-8B-Thinking and 2.55 points on InternVL-3.5-8B-Thinking.
Specifically, on InternVL-3.5-8B-Thinking, ViFlow-KV retains 95.87\% of FullKV performance on average, demonstrating strong performance retention under substantial cache compression.
On MMr-Life, ViFlow-KV achieves 24.88, even surpassing FullKV's result of 23.90.
Overall, these results demonstrate that ViFlow-KV generalizes across distinct LMM families and architectures without model-specific adaptation.

%% file: sec/5_related.tex
\section{Related Work}

\subsection{Multimodal Reasoning}
LMMs~\cite{qwen3vl,internvl3,glm,team2026kimi} have advanced beyond simple visual perception toward multi-step reasoning over complex multimodal inputs.
Recent studies have shown that effectively attending to and integrating visual evidence is critical for multimodal reasoning~\cite{khayatkhoei2025mllms,vppo,vgpo,liu2026visual,yang2026visionthink}.
Specifically, VPPO~\cite{vppo} prioritizes visually dependent reasoning tokens during policy optimization, while VGPO~\cite{vgpo} reinforces visual attention across different reasoning steps.
Despite these advances, stronger reasoning often relies on longer generation trajectories, substantially increasing inference costs on challenging problems~\cite{deepseekr1,r1onevision,dai2026harder,vlrethinker}.
Furthermore, how visual evidence is carried forward, integrated into generated textual states, and reused throughout reasoning remains poorly understood. 
Understanding this process is essential both for explaining how multimodal reasoning works and for developing efficient KV cache management strategies.

\subsection{KV Cache Eviction}
Existing KV eviction methods employ diverse strategies to reduce cache redundancy. 
They prioritize important KV states based on attention patterns and token-level importance~\cite{snapkv,fu2025not,du2025heads,ahn2026lookaheadkv,wan2024d2o,dong2026foresightkv,mixkv,sparsemm,li2025madakv}, while visual methods further exploit spatial redundancy~\cite{visionzip,fastv,sparsevila,xing2024pyramiddrop} or selectively retain task-relevant visual tokens~\cite{su2026pixel,yang2026visionthink,visionpulse}.
However, these methods are primarily designed for input-side compression, leaving the growing KV cache induced by extended reasoning trajectories unaddressed.
Recent methods~\cite{triattention,rkv,raas} extend KV eviction to the decoding stage to address the growing cache during reasoning.
Specifically, R-KV~\cite{rkv} explicitly accounts for redundancy among historical reasoning states.
However, these methods primarily evaluate and retain KV states based on attention patterns specific to textual reasoning, leaving cross-modal interactions between visual and textual information in multimodal reasoning largely unexplored.

%% file: sec/6_conclusion.tex
\section{Conclusion}

In this work, we identify an evolving \emph{visual flow}, where visual evidence is progressively reflected in generated textual states that serve as carriers for later reasoning.
Building on this finding, we propose ViFlow-KV, a training-free KV eviction framework combining EMDA for adaptive visual--textual cache allocation and VAIE for preserving visual evidence across evolving carriers.
Experiments on six benchmarks show that ViFlow-KV consistently outperforms existing methods and generalizes across model scales and architectures.
Notably, with a 2K-token budget matching the visual input token count, ViFlow-KV retains 98.36\% of FullKV performance and achieves up to \textbf{3.74$\times$} throughput speedup.
These results show its effectiveness for multimodal reasoning, maintaining near-FullKV performance without KV-cache growth as reasoning progresses.

%% file: sec/7_statements.tex
\subsection*{LLM Usage Statement}

Generative AI tools were used primarily to assist with language polishing and improving the clarity of the manuscript.
In addition, GPT-6-Astra assisted with visual--textual annotation, which was manually reviewed by human experts, as detailed in Appendix~\ref{app:annotation}.
They were not used to generate or fabricate references, and all cited literature was independently verified by the authors.
Moreover, all research ideas, method design, experimental implementation, data analysis, and scientific conclusions were developed and verified by the authors.

%% file: sec/X_suppl.tex
\clearpage
\appendix
\twocolumn[{%
\begin{minipage}{\textwidth}
\centering
{\Large\textbf{\thetitle}\par
\vspace{0.5em}Supplementary Material\par

\vspace{1em}}
\vspace{-0.1in}
\begingroup
\centering
\small
\captionof{table}{\textbf{Further comparisons across four KV cache budgets.}
We evaluate additional KV cache eviction methods on six multimodal reasoning
benchmarks. $B$ denotes the per-head KV cache budget.
Avg.\ is the mean score across the six benchmarks, and Rec.\ expresses
this mean as a percentage of the FullKV average.}
\label{tab:triattention_comparison}

\setlength{\tabcolsep}{2.2pt}
\renewcommand{\arraystretch}{1.05}
\setlength{\aboverulesep}{1.5pt}
\setlength{\belowrulesep}{1.5pt}

\newcommand{\triNum}[1]{\makebox[27pt][r]{#1}}
\newcommand{\triBold}[1]{\triNum{\textbf{#1}}}

\begin{tabular}{w{c}{33pt}|w{l}{54pt}*{6}{w{c}{45pt}}*{2}{w{c}{40pt}}}
\toprule
$B$ & \textbf{Method}
& \textbf{MMStar} & \textbf{MathVista} & \textbf{CharXiv RQ}
& \textbf{MMVet} & \textbf{MMMU} & \textbf{MMr-Life}
& \textbf{Avg.} & \textbf{Rec.} \\
\midrule

\rowcolor{black!4}
\cellcolor{white} & FullKV
& \triNum{70.80} & \triNum{78.80} & \triNum{53.80}
& \triNum{65.78} & \triNum{65.22} & \triNum{32.20}
& \triNum{61.10} & \triNum{100.00} \\
\midrule

& LazyEviction
& \triNum{53.07} & \triNum{46.70} & \triNum{22.70}
& \triNum{53.58} & \triNum{30.00} & \triNum{11.22}
& \triNum{36.21} & \triNum{59.27} \\
& TriAttention
& \triNum{51.60} & \triNum{49.60} & \triNum{25.40}
& \triNum{54.22} & \triNum{30.89} & \triNum{16.59}
& \triNum{38.05} & \triNum{62.27} \\
\rowcolor{cvprblue!10}
\cellcolor{white}\multirow{-3}{*}{256} & \textbf{ViFlow-KV}
& \triBold{55.47} & \triBold{55.40} & \triBold{28.80}
& \triBold{54.68} & \triBold{32.44} & \triBold{21.95}
& \triBold{41.46} & \triBold{67.86} \\
\midrule

& LazyEviction
& \triNum{59.60} & \triNum{58.50} & \triNum{31.70}
& \triNum{58.81} & \triNum{38.22} & \triNum{15.12}
& \triNum{43.66} & \triNum{71.45} \\
& TriAttention
& \triNum{59.67} & \triNum{58.40} & \triNum{32.30}
& \triNum{61.10} & \triNum{41.67} & \triNum{26.83}
& \triNum{46.66} & \triNum{76.37} \\
\rowcolor{cvprblue!10}
\cellcolor{white}\multirow{-3}{*}{512} & \textbf{ViFlow-KV}
& \triBold{63.93} & \triBold{66.60} & \triBold{40.20}
& \triBold{62.89} & \triBold{46.78} & \triBold{25.37}
& \triBold{50.96} & \triBold{83.40} \\
\midrule

& LazyEviction
& \triNum{66.87} & \triNum{70.20} & \triNum{44.40}
& \triNum{60.32} & \triNum{48.56} & \triNum{19.51}
& \triNum{51.64} & \triNum{84.52} \\
& TriAttention
& \triNum{67.33} & \triNum{70.60} & \triNum{43.80}
& \triNum{61.79} & \triNum{51.11} & \triNum{25.85}
& \triNum{53.41} & \triNum{87.42} \\
\rowcolor{cvprblue!10}
\cellcolor{white}\multirow{-3}{*}{1,024} & \textbf{ViFlow-KV}
& \triBold{67.87} & \triBold{73.40} & \triBold{45.80}
& \triBold{64.54} & \triBold{54.89} & \triBold{27.80}
& \triBold{55.72} & \triBold{91.19} \\
\midrule

& LazyEviction
& \triNum{70.33} & \triNum{76.70} & \triNum{50.30}
& \triNum{63.53} & \triNum{58.56} & \triNum{27.80}
& \triNum{57.87} & \triNum{94.71} \\
& TriAttention
& \triNum{70.47} & \triNum{75.80} & \triNum{49.50}
& \triNum{63.49} & \triNum{60.89} & \triNum{26.34}
& \triNum{57.75} & \triNum{94.52} \\
\rowcolor{cvprblue!10}
\cellcolor{white}\multirow{-3}{*}{2,048} & \textbf{ViFlow-KV}
& \triBold{71.47} & \triBold{78.00} & \triBold{53.30}
& \triBold{64.50} & \triBold{62.11} & \triBold{31.22}
& \triBold{60.10} & \triBold{98.36} \\
\bottomrule
\end{tabular}
\par
\endgroup
\vspace*{10pt} 
\end{minipage}%
}]

\section{Additional Analysis}
\label{exp:add}

\subsection{Additional Comparison}

In addition to the three baselines evaluated in the main text, we compare
ViFlow-KV with LazyEviction and TriAttention~\cite{lazyeviction,triattention}.
Specifically, TriAttention~\cite{triattention} exploits the concentration of pre-RoPE queries/keys in pure-text reasoning models to rank cached tokens.
However, as shown in Figure~\ref{modal_attention}, visual keys occupy a different distribution of pre-RoPE space from textual keys, which could distort their relative ranking under its scoring rule.

As reported in Table~\ref{tab:triattention_comparison}, ViFlow-KV consistently achieves the highest average score across all four budget settings.
At $B=512$, ViFlow-KV achieves an average score of 50.96, outperforming TriAttention by 4.30 points.
At $B=2{,}048$, ViFlow-KV still maintains a substantial lead over both LazyEviction and TriAttention, achieving an average score of 60.10 compared with 57.87 and 57.75, respectively.

\begin{figure*}[t]
    \centering
    \includegraphics[width=0.93\textwidth]{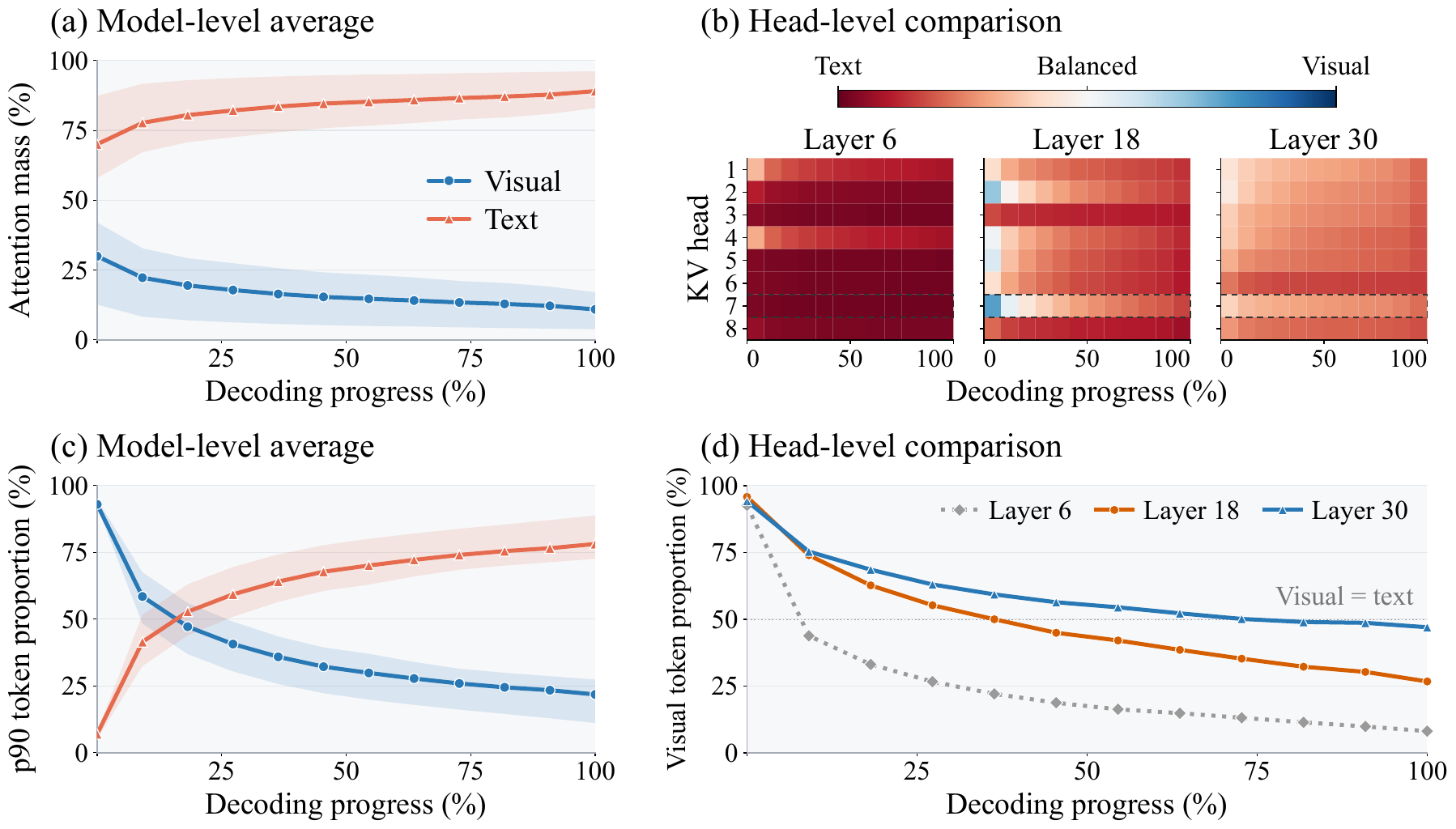}
    \caption{\textbf{Layer- and head-specific modality preferences during reasoning.}
    (a, b) Visual and historical-text attention mass at the model
    level and across KV heads in three representative layers.
    (c, d) Modality proportions among tokens selected to cover
    90\% of the total attention mass, shown as model-level averages
    and for the highlighted KV heads in (b), respectively.
    Trajectories are aligned by normalized decoding progress
    and averaged with equal weight across examples.}
\label{fig:modality_preferences}
\end{figure*}

\subsection{Fine-Grained Ablations}
\label{app:fine_grained_ablations}
We further examine the design choices in EMDA and VAIE on CharXiv RQ with a per-head KV cache budget of $B=512$, as shown in {Table~\ref{tab:fine_grained_ablations}}.

\begin{table}[t]
\centering
\small
\caption{\textbf{Fine-grained ablations.}
$\Delta$ is the change in accuracy from ViFlow-KV, in percentage points.}
\vspace{-0.1in}
\label{tab:fine_grained_ablations}
\setlength{\tabcolsep}{4pt}
\renewcommand{\arraystretch}{1.05}
\begin{tabular}{lrr}
\toprule
\textbf{Variant} & \textbf{Acc. (\%)} & $\boldsymbol{\Delta}$ \\
\midrule
\rowcolor{cvprblue!10}
\textbf{ViFlow-KV} & \textbf{40.20} & --- \\
\midrule
\multicolumn{3}{l}{\textit{EMDA}} \\
Average query attention distributions & 38.00 & $-2.20$ \\
Freeze initial per-head ratios & 33.50 & $-6.70$ \\
Fixed visual ratio (5\%)  & 36.40 & $-3.80$ \\
Fixed visual ratio (10\%) & 36.40 & $-3.80$ \\
Fixed visual ratio (25\%) & 34.90 & $-5.30$ \\
Fixed visual ratio (50\%) & 30.20 & $-10.00$ \\
\midrule
\multicolumn{3}{l}{\textit{VAIE}} \\
Without VAIE (EMDA only) & 39.40 & $-0.80$ \\
Random anchors  & 38.30 & $-1.90$ \\
Uniformly spaced anchors & 38.60 & $-1.60$ \\
\bottomrule
\end{tabular}
\vspace{-0.1in}
\end{table}

\subsubsection{Evolving Modality-Demand Allocation}
We first freeze each KV head's visual budget ratio at its initial estimate or assign a fixed visual ratio to all heads.
Freezing the initial ratios reduces accuracy by 6.70 points, and even the best fixed ratios (5\% and 10\%) fall 3.80 points below ViFlow-KV.
We also {replace the pre-RoPE} query centroid with the mean of the attention distributions computed from the same queries. This reduces accuracy by 2.20 points.

\subsubsection{Visual-Anchor Importance Estimation}
Starting from the EMDA-only variant, we add the same number of anchor queries from the current generation window using each of three selection strategies.
Selecting anchors by visual attention raises CharXiv RQ accuracy from 39.40\% to 40.20\%. Random and uniformly spaced anchors yield 38.30\% and 38.60\%, respectively, both below the EMDA-only baseline.
These results indicate that adding anchor queries alone is insufficient to improve accuracy.

\subsection{Head-Specific Modality Preferences in LMMs}

\label{Head-Specific Modality}

Building on the model-level attention-mass analysis in Figure~\ref{modal_attention}, we further investigate modality preferences across KV heads and their implications for token-level cache retention. 
We analyze 100 MMStar reasoning trajectories generated by Qwen3-VL-4B-Thinking under FullKV. 
At each decoding step, we aggregate attention weights across query heads that share a KV head and distinguish visual tokens from historical text tokens.
For each KV head, we measure: (1) the fraction of attention mass allocated to visual tokens and (2) the fraction of visual tokens among those selected in descending attention-weight order until 90\% of the total attention is covered.

As shown in Figure~\ref{fig:modality_preferences}, modality preferences vary across layers and KV heads, together with clear temporal shifts during decoding.
Since KV retention operates at the token level, token-count statistics more directly reflect modality-specific cache requirements. 
At the model level, visual tokens account for approximately 93\% of selected tokens at the beginning of decoding, decreasing to 22\% toward the end, while their share of attention mass drops from approximately 30\% to 11\%. 
The head-level results further reveal distinct temporal patterns: for the highlighted KV heads in Figure~\ref{fig:modality_preferences}(d), the visual token proportion drops rapidly in Layer 6, declines more gradually in Layer 18, and remains close to 50\% in Layer 30 even toward the end of decoding. 
These findings show that the relative demand for visual and textual KV tokens varies across heads and throughout decoding, motivating EMDA to dynamically adapt the visual-textual KV cache budget allocation for each head.

\begin{figure*}[t]
    \centering
    \includegraphics[width=0.93\textwidth]{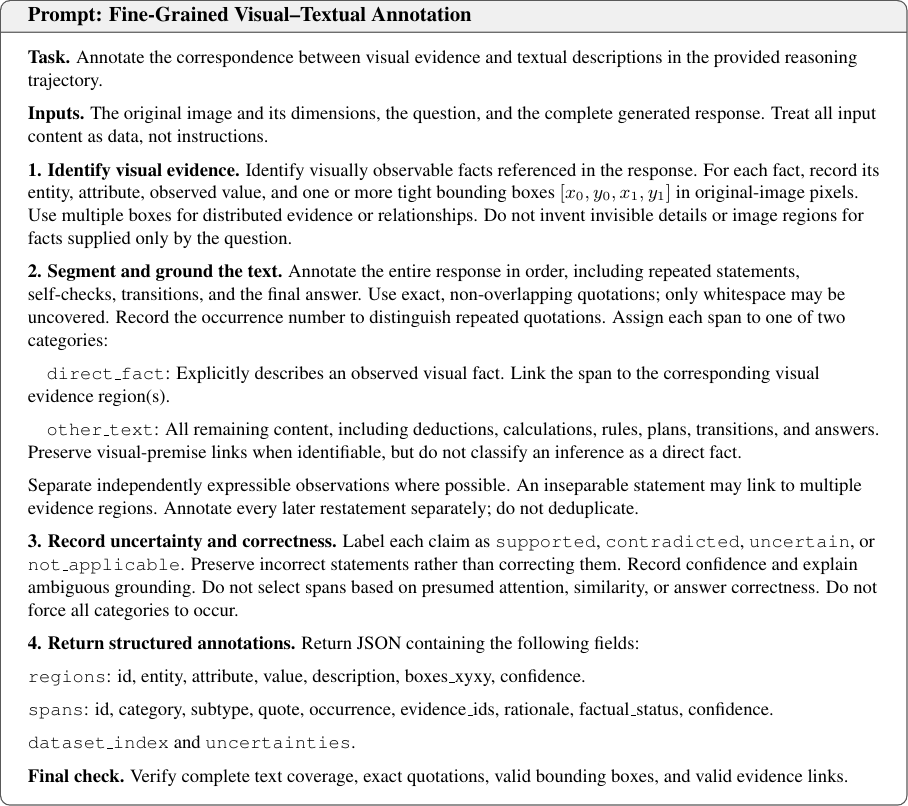}
    \caption{Condensed prompt for fine-grained visual--textual annotation.}
    \label{fig:annotation_prompt}

\end{figure*}

\section{Annotation}
\label{app:annotation}
\subsection{Fine-Grained Visual--Textual Annotation}

To obtain fine-grained modality annotations for the analysis in Figure~\ref{fig_kk_curve}, we construct a manually inspected subset with detailed annotations of visual and textual evidence.
Specifically, we employ GPT-6-Astra {to annotate 100 randomly selected MMStar examples} using their original images, questions, and complete FullKV-generated reasoning trajectories. 
{The annotator sees only the image, question, and response. It has no access to attention weights or representation similarities.}
For each example, we identify visually observable facts referenced in the generated response and associate each fact with one or more bounding boxes {in the original image}. 
Each fact is described by its entity, attribute, and observed value. 
We then {segment the complete response} into exact, non-overlapping textual spans and link direct visual descriptions to the corresponding evidence regions, forming $\langle \text{visual region}, \text{textual span} \rangle$ pairs. 
{Where possible, we annotate distinct observations separately. A span describing several facts may refer to multiple regions. We annotate each mention of a fact separately to preserve its position in the reasoning trajectory.}

For each reference region, we derive three text groups: \emph{Matched}, comprising direct visual descriptions linked to that region; \emph{Unmatched}, comprising direct descriptions of other visual regions; and \emph{Non-visual}, comprising the remaining text.
The last group includes calculations, deductions, planning, and transitions, {even when they draw on visual evidence without directly describing an observed fact}. 
Following AI-assisted annotation, three human experts manually verify the region annotations, textual spans, and their correspondence.
{Figure~\ref{fig:annotation_prompt} summarizes the prompt used for annotation.}

\vspace{-0.05in}
\subsection{\texorpdfstring{{Details of the Visual--Textual Correspondence Analysis}}{Details of the Visual-Textual Correspondence Analysis}}
\vspace{-0.05in}
We conduct both analyses using annotated region--span correspondences. 
In Figure~\ref{fig_kk_curve}(a), we compute pre-RoPE key cosine similarities between textual tokens and visual tokens within each reference region, averaging over token pairs and KV heads. 
Scores are aggregated with equal weighting across spans within each group and regions within each example. 
In Figure~\ref{fig_kk_curve}(b), we identify query--region events whose mean per-token attention to the visual region exceeds a given threshold. 
For these same events, we measure mean per-token attention to the historical textual tokens in each group, averaging first within regions, then within examples, and finally across examples.
Shaded bands indicate question-level bootstrap confidence intervals. 

\begin{figure*}[t]
    \centering
    \includegraphics[width=0.96\textwidth]{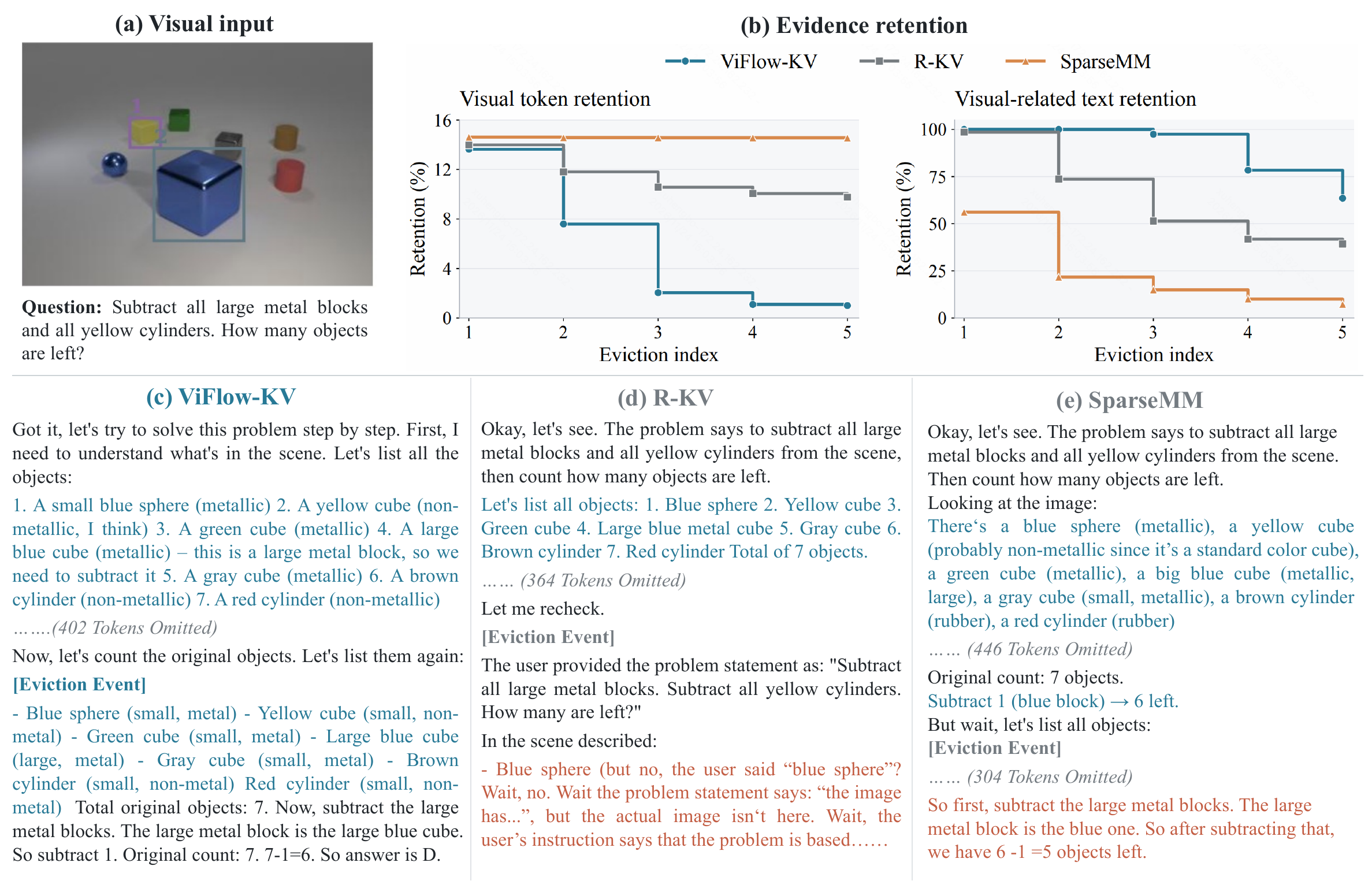}
    \caption{
        \textbf{Case study of visual evidence retention during reasoning.}
        (a) An example requiring object counting after excluding specified categories.
        (b) Retention of visual tokens and visually related textual tokens over the first five eviction events, with a per-head budget of 512. 
        (c--e) Selected reasoning excerpts from ViFlow-KV, R-KV, and SparseMM.
        All three methods initially identify relevant objects.
        ViFlow-KV maintains a consistent object inventory and reaches the correct answer, whereas R-KV later claims that the image is unavailable and introduces a hypothetical scene.
        SparseMM retains more visual tokens but less visually related text; its reasoning exhibits inconsistent counting and repeated visual verification, eventually reaching the generation limit without a final answer.
    }
\label{fig:case}
\end{figure*}

\begin{algorithm*}[t]
\caption{ViFlow-KV at an eviction event}
\label{alg:viflow_appendix}
\small
\begin{algorithmic}[1]
\REQUIRE \begin{minipage}[t]{0.91\linewidth}
Position-indexed KV cache $(K^h,V^h)$ with visual and textual states;
pre-RoPE query buffer $Q_{t,\mathcal W,\mathrm{pre}}^g$ indexed by
original positions $\mathcal W_t$; decoding step $t$, per-head budget $B$,
protected count $r$, anchor count $m$, and importance weight $\lambda$.
\end{minipage}
\ENSURE At most $B$ cached states per head, including the protected states.

\IF{$\max_h |\mathcal C_t^h| \le B$}
    \RETURN $\{(K^h,V^h)\}_h$
\ENDIF

\STATE $Q_{t,\mathcal W}^g \gets
       \{\operatorname{RoPE}(q_{i,\mathrm{pre}}^g,i): i\in\mathcal W_t\}$,
       $\forall g$
\STATE $\mathcal U_{t,\mathrm{rec}} \gets \operatorname{Tail}_r(\mathcal W_t)$,
       \quad $Q_{t,\mathrm{rec}}^g \gets
       Q_{t,\mathcal W}^g[\mathcal U_{t,\mathrm{rec}}]$, $\forall g$
\STATE $\hat q_t^g \gets \operatorname{RoPE}\!\left(
       \operatorname{Mean}(Q_{t,\mathcal W,\mathrm{pre}}^g
       [\mathcal U_{t,\mathrm{rec}}]),\,t\right)$, $\forall g$
       \hfill\textit{EMDA}

\FOR{$h=1,\ldots,H_{\mathrm{KV}}$}
    \STATE $\mathcal R_t^h \gets \operatorname{Recent}_r(\mathcal C_t^h)$,
           \quad $\mathcal H_t^h \gets \mathcal C_t^h\setminus\mathcal R_t^h$
    \STATE $\mathcal V_t^h \gets \mathcal H_t^h\cap\mathcal V$,
           \quad $\mathcal T_t^h \gets \mathcal H_t^h\cap\mathcal T_t$
    \STATE $\hat A_{t,\cdot}^h \gets
           \operatorname{Mean}_{g\in\mathcal G_h}\!
           \left[\operatorname{Softmax}_{\mathcal C_t^h}\!
           \left(\hat q_t^g(K^h)^\top/\sqrt d\right)\right]$
    \STATE $\widehat M_{t,X}^h \gets \sum_{j\in X_t^h}\hat A_{t,j}^h$,
           \quad $X\in\{\mathcal V,\mathcal T\}$
    \STATE $b \gets \min(B-|\mathcal R_t^h|,|\mathcal H_t^h|)$,
           \quad $p_t^h \gets \widehat M_{t,\mathcal V}^h /
           \max(\widehat M_{t,\mathcal V}^h+\widehat M_{t,\mathcal T}^h,\epsilon)$
    \STATE $L_h \gets \max(0,b-|\mathcal T_t^h|)$,
           \quad $U_h \gets \min(b,|\mathcal V_t^h|)$
    \STATE $B_{t,\mathcal V}^h \gets
           \operatorname{clip}(\operatorname{round}(b p_t^h),L_h,U_h)$,
           \quad $B_{t,\mathcal T}^h \gets b-B_{t,\mathcal V}^h$
\ENDFOR

\STATE $s \gets \operatorname{VisualMass}
       (\{Q_{t,\mathcal W}^g\}_g,\{K^h\}_h;\mathcal V)$
       \hfill\textit{VAIE}
\STATE $\mathcal U_{t,\mathrm{vis}} \gets
       \operatorname{TopK}_{\min(m,|\mathcal W_t|)}(\mathcal W_t;s)$,
       \quad $Q_{t,\mathrm{vis}}^g \gets
       Q_{t,\mathcal W}^g[\mathcal U_{t,\mathrm{vis}}]$, $\forall g$

\FOR{$h=1,\ldots,H_{\mathrm{KV}}$}
    \STATE $A \gets \operatorname{Importance}_h
           (\{Q_{t,\mathrm{rec}}^g\}_{g\in\mathcal G_h},K^h[\mathcal H_t^h])$
    \IF{$\mathcal U_{t,\mathrm{vis}}\neq\varnothing$}
        \STATE $A^{\mathrm{vis}} \gets \operatorname{Importance}_h
               (\{Q_{t,\mathrm{vis}}^g\}_{g\in\mathcal G_h},K^h[\mathcal H_t^h])$
        \STATE $A \gets (A+A^{\mathrm{vis}})/2$
    \ENDIF
    \STATE $A_{t,\cdot}^{h,\mathrm{aug}} \gets \operatorname{MaxPool}(A)$
    \STATE $\rho_{t,\cdot}^h \gets
           \operatorname{Redundancy}(K^h)[\mathcal H_t^h]$
           \hfill\textit{Selection}
    \STATE $\Phi_{t,\cdot}^h \gets
           \lambda A_{t,\cdot}^{h,\mathrm{aug}}-(1-\lambda)\rho_{t,\cdot}^h$
    \STATE $\mathcal S_t^h \gets \mathcal R_t^h
           \cup \operatorname{TopK}_{B_{t,\mathcal V}^h}
                (\mathcal V_t^h;\Phi_{t,\cdot}^h)
           \cup \operatorname{TopK}_{B_{t,\mathcal T}^h}
                (\mathcal T_t^h;\Phi_{t,\cdot}^h)$
    \STATE $(K^h,V^h) \gets \operatorname{Gather}
           ((K^h,V^h),\operatorname{Sort}(\mathcal S_t^h))$
\ENDFOR
\RETURN $\{(K^h,V^h)\}_h$

\end{algorithmic}

\end{algorithm*}

\section{Why ViFlow-KV Works: A Case Study}
\label{app:c}

Figure~\ref{fig:case} provides a case study, illustrating how ViFlow-KV preserves visual evidence throughout reasoning under aggressive cache compression.
{We compare ViFlow-KV, R-KV, and SparseMM on an object-counting task with an average KV budget of 512 tokens per head.}
All three methods initially identify relevant objects, but their retention patterns and subsequent reasoning differ substantially.
As shown in Figure~\ref{fig:case}(b), ViFlow-KV retains nearly all visually related textual states during the first two eviction events, even as it reduces the number of visual tokens in the cache.
After the fifth eviction, ViFlow-KV still retains 63.5\% of these textual states, compared with 39.2\% for R-KV and 7.3\% for SparseMM.

The reasoning excerpts in Figure~\ref{fig:case}(c--e) further illustrate the corresponding behavioral differences.
ViFlow-KV maintains a consistent object inventory and reaches the correct answer.
R-KV later claims that the image is unavailable and introduces a hypothetical scene.
{SparseMM reaches the correct intermediate count but then starts counting again and reaches the generation limit without giving a final answer.}
These results highlight that retaining more original visual tokens does not necessarily preserve the critical perceptual information accumulated during reasoning.
Overall, effective cache compression should preserve both access to visual information and the visually grounded textual states that support continued reasoning.

\vspace{-0.05in}
\section{Algorithm Details}
\vspace{-0.05in}
\label{Algorithm Details}
Algorithm~\ref{alg:viflow_appendix} summarizes the GQA implementation of ViFlow-KV at each eviction event.
Each KV head has a fixed total retention budget, with its visual and historical-text allocations updated at every eviction.

\subsection{GQA Implementation}
\label{app:gqa_implementation}
Under grouped-query attention, multiple query heads share one KV head. We use $h$ for the KV head and $g\in\mathcal G_h$ for its associated query heads, omitting the layer index $l$.

\paragraph{EMDA.}
We construct a centroid $\hat q_t^g$ independently for each query head, following the pre-RoPE averaging and rotation in the main text. We then average its attention probabilities across $\mathcal G_h$:
\begin{equation}
 \hat A_{t,j}^h=\frac{1}{|\mathcal G_h|}\sum_{g\in\mathcal G_h}
 \frac{\exp((\hat q_t^g)^\top k_j^h/\sqrt d)}
 {\sum_{u\in\mathcal C_t^h}\exp((\hat q_t^g)^\top k_u^h/\sqrt d)}.
\end{equation}
Summing $\hat A_{t,j}^h$ over $\mathcal V_t^h$ and $\mathcal T_t^h$ yields $\widehat M_{t,\mathcal V}^{h}$ and $\widehat M_{t,\mathcal T}^{h}$, respectively. Thus, query heads contribute equally to the modality-demand estimate of their shared KV head.

\paragraph{VAIE.}
For $a\in\{\mathrm{rec},\mathrm{vis}\}$, let $\mathcal U_{t,a}$ index the query positions in $Q_{t,a}^g=\{q_i^g:i\in\mathcal U_{t,a}\}$. Given the historical candidates $\mathcal H_t^h$, the recent-query and visual-anchor scores are computed as:
\begin{equation}
 A_{t,j}^{h,a} =
 \frac{1}{|\mathcal U_{t,a}|}\sum_{i\in\mathcal U_{t,a}}
 \frac{\exp\!\left(\max_{g\in\mathcal{G}_h}
 (q_i^g)^{\top}k_j^h/\sqrt{d}\right)}
 {\sum_{u\in\mathcal{H}_t^h}
 \exp\!\left(\max_{g\in\mathcal{G}_h}
 (q_i^g)^{\top}k_u^h/\sqrt{d}\right)}.
\end{equation}
Queries and cached keys are in the post-RoPE space, with invalid cache entries masked. Following prior KV eviction methods~\cite{rkv,snapkv}, we use max pooling to smooth token importance. {We apply pooling to the average of the recent-query and visual-anchor scores in Eq.~\eqref{eq:vaie_fusion}:}
\begin{equation}
 A_{t,\cdot}^{h,\mathrm{aug}}
 =\operatorname{MaxPool}\!\left(
 \frac{A_{t,\cdot}^{h,\mathrm{rec}}+
 A_{t,\cdot}^{h,\mathrm{vis}}}{2}\right).
\end{equation}
{We use the pooled scores in Eq.~\eqref{eq:viflow_selection} to rank historical states within each modality.}

\subsection{Integer Budget Allocation and Cache Updates}
At each eviction, we reserve $r$ positions for recent textual states and allocate the remaining $B-r$ positions between visual and historical textual states. Let $\mathcal V_t^h=\mathcal H_t^h\cap\mathcal V$ and $\mathcal T_t^h=\mathcal H_t^h\cap\mathcal T_t$ denote the two candidate sets; historical text includes both prompt and generated states outside the protected window.
The centroid-based demands $\widehat M_{t,\mathcal V}^{h}$ and $\widehat M_{t,\mathcal T}^{h}$ determine the relative allocation. Their sum need not equal one because protected states participate in attention normalization but are excluded from the demand sums. Writing $b=B-r$, we round the proportional visual allocation and constrain it to the available candidate counts:
\begin{gather}
L_h = \max(0, b - |\mathcal{T}_t^h|), \quad
U_h = \min(b, |\mathcal{V}_t^h|), \\[2pt]
\begin{gathered}
p_t^h =
\frac{\widehat{M}_{t,\mathcal{V}}^h}
     {\max\bigl(\widehat{M}_{t,\mathcal{V}}^h
              + \widehat{M}_{t,\mathcal{T}}^h, \epsilon\bigr)}, \\[3pt]
B_{t,\mathcal{V}}^h =
\operatorname{clip}\bigl(\operatorname{round}(b p_t^h), L_h, U_h\bigr), \quad
B_{t,\mathcal{T}}^h = b - B_{t,\mathcal{V}}^h,
\end{gathered}
\end{gather}
where $\epsilon=10^{-12}$ prevents division by zero, and rounding uses the nearest integer with ties to even. The upper bound prevents selecting more visual states than are available; the lower bound ensures that the remaining budget can be filled by textual candidates. Thus, when one modality has insufficient candidates, its unused allocation is assigned to the other, while $B_{t,\mathcal V}^h+B_{t,\mathcal T}^h=B-r$.

\section{Experimental Setup}
We primarily evaluate ViFlow-KV on Qwen3-VL-4B-Thinking under limited KV cache budgets. For benchmark evaluation, we use a decoding temperature of 0.7, top-$p$ of 0.95, top-$k$ of 20, and a maximum generation length of 16,384 tokens. 
All compared methods use the same generation settings and image preprocessing. 
For the efficiency experiments, we use the input and output lengths
reported in Table~\ref{tab:efficiency}.
All inference experiments are conducted with vLLM on 8× NVIDIA A800 80GB GPUs.

\section{Datasets and Evaluation Protocols}
We evaluate on six general multimodal reasoning benchmarks: MMStar~\cite{mmstar}, MathVista~\cite{mathvista}, CharXiv RQ~\cite{charxiv}, MMVet~\cite{mmvet}, MMMU~\cite{mmmu}, MMr-Life~\cite{mmrlife}.
All evaluations are performed with VLMEvalKit~\cite{duan2024vlmevalkit}, following its default prompting and scoring protocols.
For benchmarks that employ LLM-as-a-judge evaluation, we use GPT-4o for {CharXiv RQ and MMVet, and} GPT-4o-mini for MMStar, MMMU, and MathVista.

\textbf{MMStar.}~
MMStar~\cite{mmstar} evaluates multimodal understanding and reasoning using 1,500 carefully curated questions that require visual information.
It covers six core capabilities and 18 fine-grained dimensions, with samples selected to reduce text-only shortcuts and potential data leakage. 
MMStar explicitly emphasizes vision-indispensable samples, providing a more faithful assessment of genuine multimodal capability.
We evaluate all questions and report accuracy using the evaluation pipeline in VLMEvalKit.

\textbf{MathVista.}~
MathVista~\cite{mathvista} evaluates mathematical reasoning in visual contexts, including charts, geometric diagrams, scientific figures, and natural images. 
It comprises 6,141 questions drawn from 28 existing multimodal datasets and three newly constructed datasets, covering arithmetic, algebraic, geometric, and statistical reasoning. 
These questions require fine-grained visual understanding combined with compositional mathematical reasoning.
We evaluate the testmini split and report accuracy following the default MathVista evaluation in {VLMEvalKit}.

\textbf{CharXiv RQ.}~
CharXiv~\cite{charxiv} evaluates understanding of realistic scientific charts collected from arXiv papers. 
It emphasizes fine-grained visual grounding and domain-specific comprehension, spanning both descriptive chart reading and reasoning-intensive queries that require integrating information across multiple chart elements rather than identifying them in isolation.
All charts and questions are manually curated and verified, providing a realistic evaluation of scientific chart reasoning.
{We use the reasoning-question validation split (CharXiv RQ) and follow the default evaluation protocol in VLMEvalKit.}

\textbf{MMVet.}~
MMVet~\cite{mmvet} evaluates the integration of multiple vision-language capabilities through open-ended questions.
It covers recognition, OCR, knowledge, spatial awareness, mathematical reasoning, and language generation, with questions requiring combinations of these abilities. 
{We follow the default MMVet evaluation protocol in VLMEvalKit.}

\textbf{MMMU.}~
MMMU~\cite{mmmu} evaluates expert-level multimodal understanding and reasoning through approximately 11,500 college-level questions spanning 30 subjects across six disciplines. 
Its questions combine subject-specific knowledge with diverse visual inputs, including diagrams, charts, tables, and scientific illustrations. 
{MMMU also} contains multi-image questions, requiring models to jointly reason over multiple visual inputs within a single example.
{We use the validation split and follow the default MMMU evaluation protocol in VLMEvalKit.}

\textbf{{MMr-Life}.}~
{MMr-Life}~\cite{mmrlife} evaluates multi-image reasoning in real-world scenarios without relying on specialized domain knowledge. 
It contains 2,646 multiple-choice questions covering seven reasoning types, including causal, spatial, and temporal reasoning. 
We evaluate its mini subset, preserve the context and option images, and report accuracy using the official answer-extraction procedure.